\documentclass[conference, A4]{IEEEtran}
\IEEEoverridecommandlockouts
\usepackage{cite}
\usepackage{amsmath,amssymb,amsfonts}
\usepackage{algorithmic}
\usepackage{graphicx}
\usepackage{textcomp}
\usepackage{tabularx}
\usepackage{xcolor}
\usepackage{subfigure}
\usepackage{subfloat}
\def\BibTeX{{\rm B\kern-.05em{\sc i\kern-.025em b}\kern-.08em
    T\kern-.1667em\lower.7ex\hbox{E}\kern-.125emX}}

\makeatletter
\let\old@ps@headings\ps@headings
\let\old@ps@IEEEtitlepagestyle\ps@IEEEtitlepagestyle
\def\confheader#1{%
\def\ps@IEEEtitlepagestyle{
\old@ps@IEEEtitlepagestyle
\def\@oddhead{\strut\hfill#1\hfill\strut}
\def\@evenhead{\strut\hfill#1\hfill\strut}
}
\ps@headings
}
\makeatother
\confheader{
\small{Proceedings of the 13th RSI International Conference on Robotics and Mechatronics (ICRoM 2025), Dec. 16-18, 2025, Tehran, Iran} 
}
\usepackage[pscoord]{eso-pic}
\newcommand{\placetextbox}[3]{
\setbox0=\hbox{#3}
\AddToShipoutPictureFG*{ \put(\LenToUnit{#1\paperwidth},\LenToUnit{#2\paperheight}){\vtop{{\null}\makebox[0pt][c]{#3}}}
}
}
\placetextbox{.5}{0.055}{\textbf{\small{Proceedings of the 13th RSI International Conference on Robotics and Mechatronics (ICRoM 2025), Dec. 16-18, 2025, Tehran, Iran}}}

\begin{document}

\title{Kinematic Modeling of Bio-Inspired Hybrid Gough-Stewart Manipulator via Deep-Learning Methods}

\author{
    \IEEEauthorblockN{
        Mohammad Montazeri\IEEEauthorrefmark{1}, 
        Parsa Namazian\IEEEauthorrefmark{1}, 
        Mehdi Tale Masouleh\IEEEauthorrefmark{2}, 
        Mohammadreza Nayeri\IEEEauthorrefmark{2},
        Ahmad Kalhor\IEEEauthorrefmark{2}
    }
    \IEEEauthorblockA{
        \IEEEauthorrefmark{1}Human and Robot Interaction Laboratory, School of Mechanical Engineering, University of Tehran, Tehran, Iran \\
        \IEEEauthorrefmark{2}Human and Robot Interaction Laboratory, School of Electrical and Computer Engineering, University of Tehran, Tehran, Iran \\
        Emails: mohammadmontazeri@ut.ac.ir, parsanamazian@ut.ac.ir, m.t.masouleh@ut.ac.ir, m.nayeri@ut.ac.ir, akalhor@ut.ac.ir
    }
}

\maketitle

\begin{abstract}
Kinematics in the scope of robotics refers to the study of motion without reference to the causes of motion, focusing on the governing relationship between joint-space parameters and the task-space parameters. The main purpose of this paper is to solve the kinematics of a serial chain of bio-inspired Gough-Stewart parallel robots, which have the potential capability of modeling natural actuators such as the human leg. In this study, a novel neural network model is introduced that can be used as an alternative to existing modeling approaches by implementing an innovative network architecture. To achieve this, a dataset is generated within the hypothetical workspace of the Gough-Stewart Manipulator (GSM) using the simple independent inverse kinematics equations at first. By feeding this dataset into the network, the model is trained to obtain the pose of the workpiece of a unit Gough-Stewart manipulator according to the given lengths of its six actuators and the geometry of its two plates. Then, by concatenating this model for an arbitrary number of Stewart segments, the forward kinematics solution of any Serially-Connected Gough-Stewart Platform (SCGP) is achieved. Finally, the results obtained from direct kinematics model are validated through several case studies and compared with prior models in the literature. By discussing the applications of the serial-parallel Gough-Stewart mechanism in biomechanics and natural actuator modeling, it is concluded that the proposed model is suitable for both medical and industrial use.
\end{abstract}


\section{Introduction}

% \subsection{The Role of Robotics in Modern Engineering}
Robotics has transformed industries ranging from manufacturing to healthcare by
introducing automation and precision in complex tasks. Robots can be classified
using different categorizations such as their size, application, and function,
with the latter being the most comprehensive and common categorization. Based
on function, robots can be classified as serial manipulators, parallel motion generators, mobile robots, swimming robots, and
flying robots~\cite{Angeles}. While serial robots are known for their extensive
reach, parallel robots have gained attention for their superior precision,
rigidity, and load-carrying capacity. Parallel robots, characterized by closed
kinematic chains, provide a robust alternative for applications demanding high
accuracy and stability~\cite{Namazian}. To achieve the precision and heavy task
capacity of parallel configurations along with the vastitude of the workspace
of serial manipulators at the same time, hybrid configurations consisting of
both serial and parallel schemes has been proposed
\cite{Antonov}\cite{Elsamanty}. Serial-parallel kinematic chains are created by
sequentially attaching several parallel manipulators, which are extremely
useful in bio-inspired robotics. Biological structures such as caterpillar
bodies or elephant trunks could be modeled using a serial configuration of
numerous parallel mechanisms~\cite{Lafmejani Oct}.

% \subsection{The Stewart Platform: A Benchmark in Parallel Robotics}
Among various parallel robotic designs, the Stewart platform stands out as a
pioneering example.
The Gough-Stewart manipulator, commonly referred to as the Stewart platform, is
a well-established parallel manipulator characterized by its six degrees of
freedom (DoF) and its unique architecture, which consists of a fixed base and a
moving platform connected by six extensible legs. This design allows for high
precision and load-carrying capacity, making it particularly suitable for
applications such as flight simulators and robotic surgery. 

The foundational work
by Gough and Stewart has inspired a multitude of studies focusing on various
aspects of the manipulator, including kinematics, dynamics, and control
strategies~\cite{Mendez}. For instance, the kinematic modeling of the Stewart
platform has been explored with methods developed to solve both
direct and inverse kinematics, which are crucial for effective control and
operation~\cite{Yang}\cite{Zhao}. However, dynamic analysis has received comparatively 
less attention due to the complexity and computational challenges of its 
governing equations~\cite{Kamali}.%(Cao et al., 2009). %(Gallardo-Alvarado, 2012; Cao et al., 2011). %(Cruz et al., 2005).

% \subsection{Solving Kinematics}
The forward kinematics problem involves determining the
position and orientation of the platform based on the lengths of its six
actuators, while the inverse kinematics problem entails calculating the
necessary actuator lengths to achieve a desired position and orientation~\cite{Marty}.

The forward kinematics of the Gough-Stewart platform can be complex due to the
nonlinear nature of the equations involved~\cite{Xie and Dai}. Various methodologies have been
proposed to solve these equations. For instance, Trawny et al. developed
algorithms that compute the forward kinematics by leveraging the multiplication
matrix and its eigenvectors, providing a systematic approach to derive the
platform's pose from actuator lengths~\cite{Trawny}. Additionally, Alwan and
Sarhan utilized a Simulink model to derive the forward kinematics equations,
demonstrating the relationship between actuator lengths and the platform's
position and orientation~\cite{Alwan}. Porta and Thomas addressed the FKP of Gough-Stewart mechanisms by
introducing virtual legs and deriving closure polynomials whose roots enable
trilateration-based computation of platform poses without variable elimination;
this method successfully solves 30 out of 34 platform topologies, though it
does not yet extend to the most complex cases requiring two or more virtual
legs~\cite{Porta}.

Xie et al. addressed the forward kinematics problem (FKP) of the Gough-Stewart
mechanism by formulating it as an unconstrained optimization problem on the Lie
group manifold SE(3) and developing Lie group-based Gauss-Newton and
Levenberg-Marquardt iterative algorithms~\cite{Xie}. Although this
framework enhances robustness and reduces sensitivity to initial guesses
compared with conventional Euclidean or quaternion-based methods, it remains a
numerical iterative approach, not a general analytical solution, and thus
provides local solutions that depend on the chosen initial configuration.

Zhou et al. emphasized the advantages of parallel manipulators,
including simpler inverse kinematics compared to serial manipulators, which is
particularly beneficial in applications requiring high precision~\cite{Zhou}.
Furthermore, Zhao et al. proposed a velocity screw approach to derive the
inverse kinematics equations, which allows for a unified representation of
angular and linear velocities, thereby simplifying the computation~\cite{Zhao}.

The kinematic analysis of the Gough-Stewart platform has also been enhanced
through the use of advanced computational techniques. For example, Méndez et
al. explored co-simulation methods using ADAMS and MATLAB, which facilitate a
comprehensive analysis of both kinematics and dynamics~\cite{Mendez}. This
integration of simulation tools allows for a more robust understanding of the
manipulator's behavior under various operational conditions.

% \subsection{Machine Learning and Neural Networks in Robotics}
Machine learning techniques, neural networks, in
particular, excel in approximating non-linear functions, making them ideal for
mapping the relationship between joint parameters and end-effector positions in
robotic systems~\cite{Nourian Q}. The complexity of kinematic equations, especially for parallel
manipulators like GSMs, necessitates the use of advanced computational methods
for a thorough understanding of the manipulator's geometric properties. Unlike
traditional methods, which require extensive computational resources, neural
networks provide a faster and more adaptive solution, particularly when
handling complex or redundant configurations.

One study proposes using deep reinforcement learning (DRL) to solve the inverse kinematic problem (IKP) and redundancy resolution of Serially-connected Gough-Stewart Platform (SCGP). The use of DRL eliminates the need for a predefined dataset~\cite{Nourian}.

In~\cite{Sharkawy}, Sharkawy introduced a multilayer
feed-forward neural network (MLFFNN) for solving the forward and inverse
kinematics of a 2-DOF planar robot, generalizable to any DOF manipulator. In~\cite{Kang}, Kang et al. used NNs to reduce the time required to
define the forward kinematics of a hybrid Exechon robot with parallel-serial
structure. Two radial basis function networks were trained to learn the
parallel and serial kinematics separately and then integrated into a complete
model. Parikh and Lam addressed the FKP of a Gough-Stewart platform
(GSP) in~\cite{Parikh and Lam 2009} and proposed an iterative NN strategy for
its real-time solution to a desired level of accuracy. Zhu et al. developed a
hybrid algorithm in~\cite{Zhu}, using an artificial bee colony (ABC)-optimized
BP neural network (ABC-BPNN) and a modification of Newton's method (QMn-M) to
address the FKP of GSPs. 

% \subsection{Novel Contributions of This Study}
This paper introduces a novel approach to solving the kinematics and redundancy
of bio-inspired Stewart platforms using deep learning techniques. Unlike
traditional methods, which rely on iterative computations and time consumptive
numerical calculations, the proposed framework leverages neural networks to
provide real-time solutions. The study aims to bridge the gap between
theoretical models and practical applications with a focus on bio-inspired
actuators and exoskeletons.

Unlike prior research which focus on single GSMs, this study advances the
solutions to two or more GSMs serially stacked upon each other. This will enable
the biomechanical applications of such robotic
manipulators. The solution is then generalized for different sizes of GSMs,
making it exploitable for applications requiring adjustable sizes of
manipulators. 

% \subsection{Structure of the Paper}
The remainder of this paper is organized as follows: First of all, Section 2
provides an overview of the kinematic modeling of the Stewart platform,
including forward and inverse kinematics for single and multi-segment
platforms. Section 3 highlights obtained results and
their implications. Section 4 concludes with a discussion on future research directions.

\begin{figure}[t]
  \centering
  \includegraphics[width=0.3\textwidth]{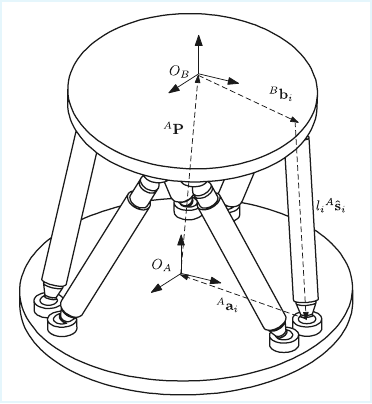}
  \caption{A closed kinematic loop in a unit Gough-Stewart platform.}
  \label{fig:FKP}
\end{figure}

\section{Deep Learning Based Forward Kinematics}
In robotics, forward kinematics refers to the problem in which, given the
configuration of the joint space, the corresponding configuration of the task
(operational) space of the robot is determined. The Gough-Stewart robot has six
prismatic actuators whose variable lengths define the robot's pose. Each of
these six links is connected at its two ends to the lower and upper platforms
by a universal (U) or spherical (S) joint, respectively. Considering the lower
platform of the robot as the fixed base, the upper platform serves as the
robot's \textit{end-effector}~\cite{Lafmejani}. The six degrees of freedom
in the task space of this robot, consist of three translational components \(x, y, z\) and
three rotational components \textit{roll}, \textit{pitch}, and \textit{yaw}.

\subsection{Mathematical Considerations}
According to~\cite{Taghirad}, Fig.~(\ref{fig:FKP}) shows the vectors in the following formulations. The fixed frame \(\{A\}\), is located at \(O_A\) on the base and the moving frame \( \{B\} \) is attached at \( O_B \) on the platform. Each actuator connects a point \( a_i \) on the base to a point \( b_i \) on the platform, with a length \( l_i \) and direction defined by the unit vector \( s_i \). The position and orientation of the moving platform are represented by the vector \( P \) and rotation matrix \( R_b \), respectively~\cite{Assal}. In the following equations, the subscripts \(i\) refer
to the actuator number, which can vary from 1 to 6. The superscripts \(A\) and
\(B\) indicate the coordinate frame with respect to which the corresponding
matrix or vector is expressed~\cite{Taghirad}.

Each Stewart platform has six linear actuators, each forming a kinematic loop.
The kinematic loop equation corresponding to the \(i^{\text{th}}\) actuator is
given as follows:

\begin{equation}
  l_{i} {}^{A} \mathbf{\hat{s}}_{i} = {}^{A} \mathbf{P} + {}^{A} \mathbf{R}_{B} {}^{B} \mathbf{b}_{i} + {}^{A} \mathbf{a}_{i}
\end{equation}

By multiplying both sides of the equation by their respective conjugates, the
equation can be simplified to the following form:

\begin{equation}
  l_{i} ^{2} = [{}^{A} \mathbf{P} + {}^{A} R_{B} {}^{B} \mathbf{b}_{i} + {}^{A} \mathbf{a}_{i}]^{T} [{}^{A} \mathbf{P} + {}^{A} R_{B} {}^{B} \mathbf{b}_{i} + {}^{A} \mathbf{a}_{i}]
\end{equation}

In order to obtain a numerical solution for the forward kinematics of this
robot, a system of 6 equations including the platform kinematic loops is
formulated and solved~\cite{Tao}. Each of these six equations is dependent on the others
and cannot be solved independently. As a result, to solve this system,
numerical methods or neural networks are usually employed. As mentioned in the literature review, the closest study to the problem of this paper
has used a numerical solution of this system by the Newton and
Levenberg-Marquardt methods, which outputs the position and orientation of the
platform. Finally, the forward kinematics solution of the robot can be defined
as a \(4 \times 4\) transformation matrix for the \(i\)-th Gough-Stewart robot
in its local coordinates:

\begin{equation}
  \mathbf{{}^{\mathrm{i-1}}T_{\mathrm{i}}} =
  \begin{bmatrix}
    \mathbf{{}^{\mathrm{i-1}}R_{\mathrm{i}}} & \mathbf{{}^{\mathrm{i-1}}p_{\mathrm{i}}} \\
    \mathbf{0_{\mathrm{1\times 3}}}          & 1
  \end{bmatrix}_{4\times4}
\end{equation}

For a serial-parallel hyper-redundant mechanism based on \(N\) Gough-Stewart
platforms, the overall forward kinematics is obtained by the successive
multiplication of the square transformation matrices of the platforms. The
result of this multiplication corresponds to the transformation matrix of the
entire mechanism. To obtain the position and orientation of the robot's end
frame, the matrices \(R\) and \(P\) can be extracted from this square
transformation matrix.

\begin{equation}
  \mathbf{{}^{\mathrm{G}}T_{\mathrm{N}}} = \mathbf{{}^{\mathrm{G}}T_{\mathrm{1}}}  \mathbf{{}^{\mathrm{1}}T_{\mathrm{2}}}  \mathbf{{}^{\mathrm{2}}T_{\mathrm{3}}}  ... \mathbf{{}^{\mathrm{N-1}}T_{\mathrm{N}}} \label{eq:stacking}
\end{equation}

\begin{figure}[t]
  \centering
  \includegraphics[scale=.09]{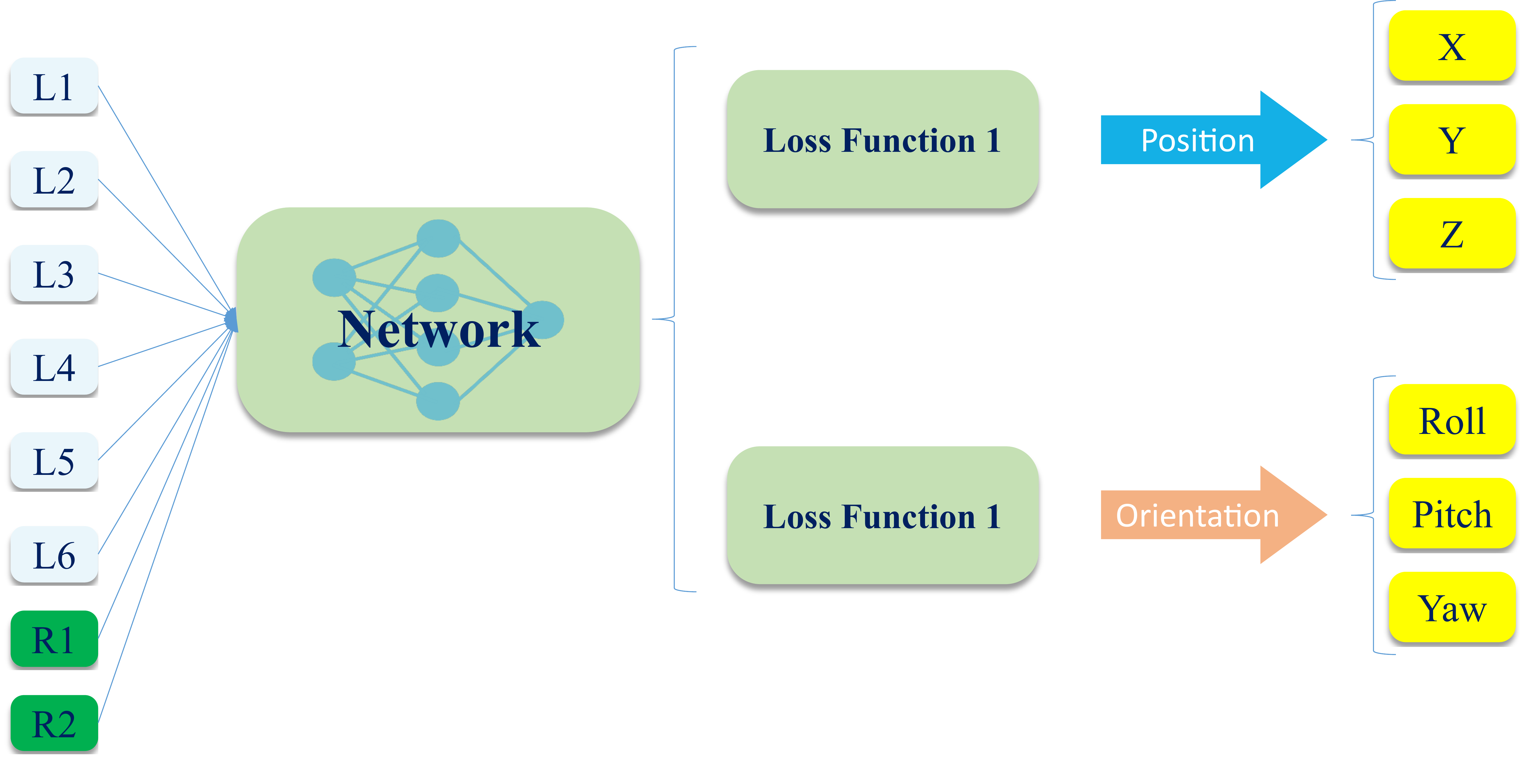}
  \caption{Inputs and outputs of DL agent with two loss functions.}
  \label{fig:MLP}
\end{figure}

\subsection{Forward Kinematics Solution of a Single Stewart Platform via Deep Learning}
Deep learning has emerged as a powerful tool for addressing complex kinematic
problems in robotics. Neural networks can approximate the highly nonlinear
functions inherent in forward and inverse kinematics. By training on large
datasets, these models learn the relationships between input parameters (e.g.,
actuator lengths) and outputs (e.g., platform pose). As mentioned before, the
forward kinematics problem in a single GS segment includes six dependent
equations that are highly coupled and can not be solved without numerical
methods. Using Deep Learning agents in this scenario instead of numerical
solutions can benefit from the independency from complex equations. In this
section, this method is investigated as an alternative to the previous
numerical solutions. This paper extends the previous studies on solving FKP with
neural networks by introducing a more precise and smaller network, making it ideal for real-time applications. Then,
this solution is generalized for different sizes of Gough-Stewart platforms,
making it applicable for scenarios that require robots of varying sizes.

Figure~\ref{fig:MLP} shows the inputs and outputs of the multi-layer perceptron
(MLP) used for solving the FKP of a single-segment Gough-Stewart platform. The
six actuator lengths, according to the FKP definition, reside in the inputs of
the model. Moreover, the radii of the top and bottom plates \(\left(r_{top},
r_{bottom}\right)\) of the robot are also present in the inputs. That is
another contribution of this section, which generalizes the agent to different
sizes of a Gough-Stewart manipulator. To add these two parameters to the model,
the dataset was expanded for a limited range of radii of both top and bottom
plates. This expansion in the dataset also led to better training and higher
precision of the model.

It is also apparent from Figure~\ref{fig:MLP} that two separate loss functions
are used in this model. At first tries, various MLP structures were tested with
only one loss function being minimized over all 6 parameters of task space.
This resulted in very poor estimations. In some attempts to find the problem,
some cases were studied with constant values of roll, pitch and yaw. In other
words, the model was trained on a dataset whose three orientational parameters
were constant all over the dataset. This model predicted the three
translational parameters of the end-effector very well in any test case with
the same values of roll, pitch and yaw as the dataset. On the other hand, the
same strategy was used in another model with constant values for translational
parameters. In that case, the model was able to predict the rotational
parameters accurately whenever the \(x, y, \text{and} z\) parameters were given
the same as the dataset. Those observations ignited the idea of isolating
positional and rotational parameters. To do so, two separate loss functions
were defined in the propagation phase of training, each being optimized to
predict half of the output layer. Note that these loss functions are defined in
parallel; meaning that they do NOT act serially after each other. In other
words, in each epoch, it is like that two segregated models are being trained
on the same dataset simultaneously. As a result, the MLP encompasses two loss
functions which might even be the same function, but used to predict position
and orientation separately. The result of such structures overcame the models
with one objective function in terms of precision and accuracy. Due to the
highly different nature of orientation and position, this observation is
justifiable. The difference in units and entire essence of angles
compared to distances, makes it hard to find the relation of both of them with the
inputs of the problem. Even normalization of their values does
not entirely compensate the complexity of this problem.

\begin{figure}[t]
  \centering
  \includegraphics[scale=.25]{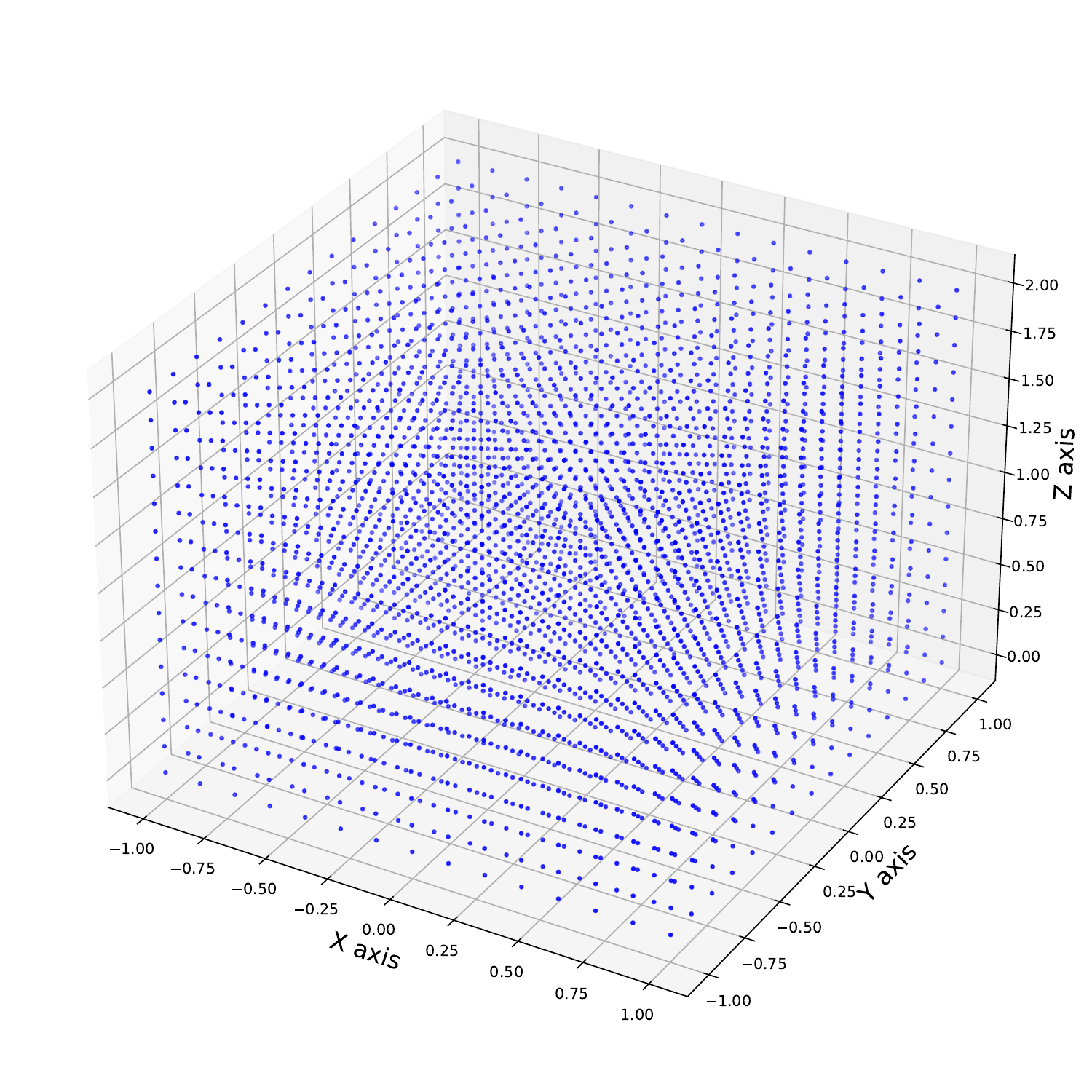}
  \caption{A demonstration of the presumed point cloud workspace of a GSM.}
  \label{fig:dataset}
\end{figure}

The model is trained using a dataset that spans a presumed cubical workspace of
the manipulator. This dataset is gathered using the six independent equations
of inverse kinematics of the robot. In other words, the entire point cloud of
the dataset is used as the input of the IK problem, and the lengths of the six
actuators are obtained as its output. That is only possible because, unlike the
forward problem, the inverse kinematics of a single GSM includes six independent
equations that can be solved individually. Figure~\ref{fig:dataset}
demonstrates the cubical workspace, which is limited to two meters in \(x, y,
\text{and } z\). In addition to the spatial points, the generated dataset also
includes the radii of the robot's upper and lower platforms. Moreover, the
\textit{Roll}, \textit{Pitch}, and \textit{Yaw} angles are also provided as
variables for each of these points and radii. Table~\ref{tab:dataset} presents
a summary of the final collected dataset.

% \onecolumn
\begin{table}[t]
  \caption{Summary of the final collected dataset information}
  \label{tab:dataset}
  \centering
  \begin{tabularx}{0.44\textwidth}{|l|X|l|}
    \hline
    Parameter                        & Symbol                     & Value                     \\
    \hline
    Dataset size                     & $N$                        & $658,503$                 \\
    \hline
    Number of points in 3D space & $N_{points}$               & $24,389$                  \\
    \hline
    Link lengths   {\begin{tiny}$(i = 1, 2, \cdots, 6)$\end{tiny}}                  & $L_i$ & $58 \,$cm to $2.28$m   \\
    \hline
    Upper platform (disk) radius     & $R_1$                      & $30 \,$cm to $90 \,$cm    \\
    \hline
    Lower platform (disk) radius     & $R_2$                      & $50 \,$cm to $100 \,$cm   \\
    \hline
    Length and width coordinates     & $X, \, Y$                  & $-50 \,$cm to $50 \,$cm   \\
    \hline
    Height coordinate                & $Z$                        & $50 \,$cm to $100 \,$cm   \\
    \hline
    Roll, Pitch, and Yaw angles      & $\theta, \, \phi, \, \psi$ & $-30^\circ$ to $30^\circ$ \\
    \hline
  \end{tabularx}
\end{table}
% \twocolumn

Many architectures were tested to find the best network for the problem in this
section. After examining various architectures of the agent and hyper-parameters
of the learning process, the best model was a feed-forward, fully-connected MLP
with 7 hidden layers among the first group of trials. To make sure that there was no better alternative, the \textit{Optuna}
framework was utilized. Optuna is a library in Python that automates searching
for the best hyper-parameters in learning problems. Thus, Optuna was then used
to find a model that most likely results in the least error when tracking a
desired trajectory. After several attempts with various search spaces to use
this tool, the best model was found with fewer layers but more neurons. That
said, the overall performance of the agents was introduced as a combination of
computational complexity, time efficiency, and precision. In total, the best
model was that found by Optuna, although it had a small difference from the
manually achieved agent.

\begin{figure}[t]
  \centering
  \includegraphics[scale=.125]{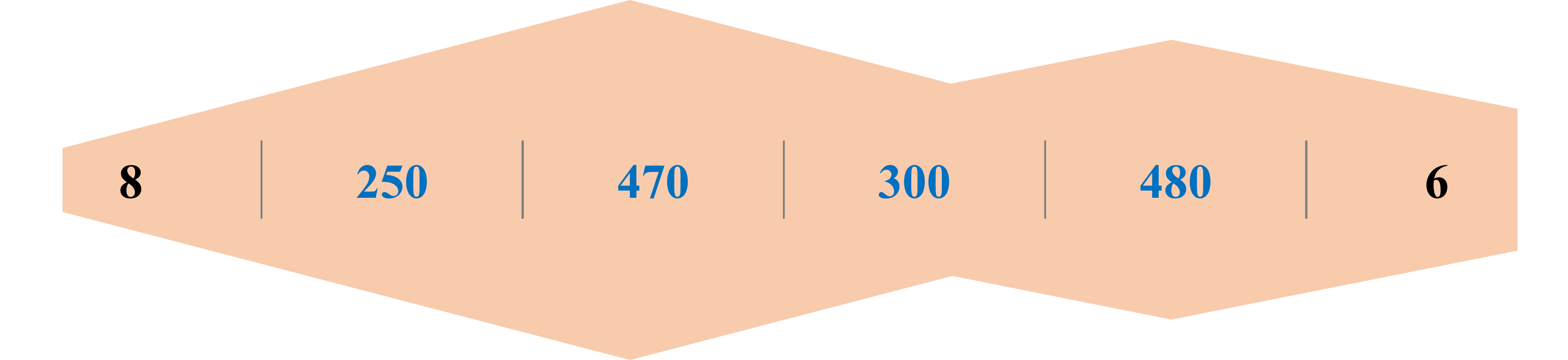}
  \caption{Number of neurons in each layer of the proposed model.}
  \label{fig:new-model}
\end{figure}

The optimality of the obtained model can not yet be conclusive. That's because
all models were derived from a limited search space. Therefore, this paper
suggests this model as a suboptimal agent compared to other models tested in
the search space. As mentioned before, several search spaces have been used to find the best model among global search area so that the discovered suboptimal agent gets closer to the universally optimal. Table~\ref{tab:optuna} shows one of these search spaces which includes the number of layers, number of neurons, batch size, types of loss functions, number of training epochs, activation functions, and the dataset itself. The final MLP suggested in this section is
the model found using Optuna, whose main parameters are highlighted in
Table~\ref{tab:model-param}. Figure~\ref{fig:new-model} also represents this model's
architecture.

\begin{table}[t]
\centering
\caption{A sample search space for hyperparameter tuning with \textit{Optuna}.}
\label{tab:optuna}
\renewcommand{\arraystretch}{1.3}
\setlength{\tabcolsep}{1pt}
% \rowcolors{1}{gray!20}{gray!20}
\begin{tabular}{|l|l|}
\hline
\textbf{Number of Layers:} & 2 -- 9 \\ \hline
\textbf{Number of Neurons:} & 8 -- 1024 (log scale) \\ \hline
\textbf{Batch Size:} & 40 -- 80 (log scale) \\ \hline
\textbf{Dataset Division:} & Train: 0.8, \quad Test: 0.2 \\ \hline
\textbf{Learning Rate:} & $5 \times 10^{-5}$ -- $1 \times 10^{-3}$ (log scale) \\ \hline
\textbf{Number of Trials:} & 450 \\ \hline
\textbf{Number of Epochs:} & 25 \\ \hline
\textbf{Dataset Size:} & 50,000 \\ \hline
\textbf{Optimizer:} & Adam \\ \hline
\textbf{Activation Function:} & Leaky ReLU (-0.01 slope) \\ \hline
\textbf{Loss Function Options:} & MSE, MAE, Huber Loss \\ \hline
\textbf{Criterion:} & Loss Minimization \\ \hline
\end{tabular}
\end{table}

\begin{table}[t]
  \centering
  \caption{Neural network parameters for the forward kinematics model}
  \label{tab:model-param}
  \begin{tabularx}{0.48\textwidth}{|X|X|}
    \hline
    Hyperparameter                                                                   & Best model by \textit{Optuna} \\
    \hline
    \textbf{Number of hidden layers}                                                  & 4                                         \\
    \hline
    \textbf{Loss functions for position and orientation}                                 & Huber Loss \& Huber Loss                                \\
    \hline
    \textbf{Number of training epochs}                                       & 100                                       \\
    \hline
    \textbf{Learning rate}                                                      & 0.0002568                                 \\
    \hline
    \textbf{Activation function}           & Leaky ReLU (-0.01 slope)                                                                 \\
    \hline
    \textbf{Optimizer}                     & Adam                                                                                     \\
    \hline
  \end{tabularx}
\end{table}

Section~\ref{sec:results} shows how the trained MLP tracks the desired spiral
trajectory as a test. Compared to numerical results, this agent seems to have
acceptable precision. Thus, the model suggested in this section can be
considered as a learning-based alternative to the optimization-based model
introduced in the literature. Using one of these models, the
transformation matrix of the single Gough-Stewart segment can be calculated.
Afterwards, equation~\ref{eq:stacking} applies the obtained transformation
matrices of all segments, calculated individually, to find the overall
transformation matrix of the GSHP. In other words, using one FK agent and
applying it to each single segment, the forward kinematics of the entire robot
can be achieved in global space.

\subsection{Forward Kinematics Solution of a Serial-Parallel Stewart Mechanism}
In this section, the obtained neural network model is used separately for an
arbitrary number (N) of stacked Gough-Stewart platforms. Using
equation~\ref{eq:stacking}, the transformation matrix of each platform can be
successively multiplied to obtain the overall transformation matrix of the
final frame with respect to the base frame. For this purpose, the
best-performing neural network model among those trained in the previous
section must be selected.

An important point here is that neural network models can never achieve
\(100\%\) accuracy. Moreover, using a model with a certain level of error, even
a small one, in a serial and cumulative manner leads to accumulated error.
Consequently, as the number of Stewart platforms in the intended mechanism
increases, the forward kinematics output of the neural network deviates further
from the true value. With this in mind, the expectations from the results in
this section should be adjusted accordingly.

To compensate for this limitation, another crucial aspect must be
considered—the computation time and resources required, which should also be
factored into the comparison between this model and previous approaches. The
time required to compute the forward kinematics of a single Stewart platform
using the neural network model is significantly shorter than that of numerical
or optimization-based models.

In numerical methods, each forward kinematics problem requires repeating all
computational steps from scratch. In contrast, once a neural network model is
trained and tested, it is ready for use, and the program only needs to apply
the trained model to the input data—no new massive calculations are performed.
In other words, the training phase of the model demands considerable time and
powerful computational infrastructure (including CPU, GPU, and RAM), but after
training, the inference time of the neural network model is much shorter than
that of numerical models.

Considering this point, a more comprehensive comparison can be made between the
numerical approach and the machine learning-based model. In the following case
studies, in addition to showing the Cartesian results of the robot and
comparing their errors relative to the numerical solution, the computation time
required for each method is also reported to enable an all-encompassing
evaluation.

\section{Results and Discussion} \label{sec:results}
This chapter covers the results of the previous section. The validation process of the models is based on comparing the outputs of the neural network model and the mathematical model derived from~\cite{Namazian} for identical input values.

To provide a thorough comparison, several distinct test cases are considered. In these cases, varying numbers of Stewart platforms with different radii within the mechanism under study are examined. For each example, a specific function is assigned to the actuators, and the corresponding end-effector pose (position and orientation) of the robotic mechanism is recorded using both the mathematical model and the machine learning model. Additionally, the computation time required by each model—using the same system resources—is reported.

\begin{figure}[t]
  \centering
  \includegraphics[scale=.5]{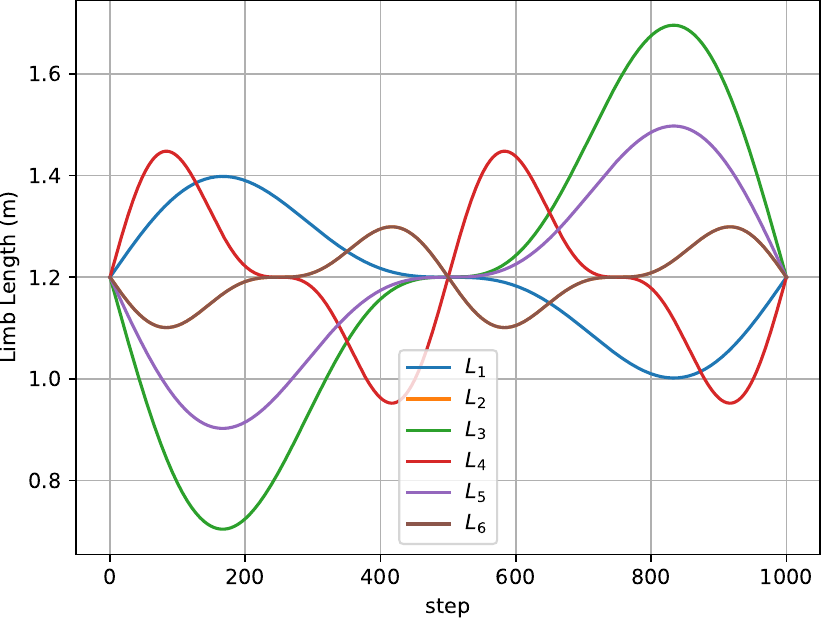}
  \caption{The lengths of the six links of the Stewart platforms in Figure~\ref{sample-figure-8}, which are repeated similarly for all ten platforms.}
  \label{fig:N10-lengths}
\end{figure}

As illustrated in Figure~\ref{fig:N10-lengths}, for the first example, the lengths of links 1 to 6 of the $N$-th platform are defined according to the following relations:

\begin{equation}
	\begin{aligned}
		l_{1}(t) &= 0.5 + 0.02f(t), \quad
		l_{2}(t) = 0.5 - 0.01g(t) \\
		l_{3}(t) &= 0.5 - 0.03f(t), \quad
		l_{4}(t) = 0.5 + 0.025g(t) \\
		l_{5}(t) &= 0.5 - 0.025f(t), \quad
		l_{6}(t) = 0.5 - 0.01g(t)
	\end{aligned}
\end{equation}

In these relations, the functions $f(t)$ and $g(t)$ are oscillatory functions based on the Fourier series.

\begin{equation}
	\begin{aligned}
		f(t) &= \sum_{n=1}^{2} \frac{4}{\pi n} \sin{\frac{n\pi t}{6}} \\
		g(t) &= \sum_{n=1}^{2} \frac{4}{\pi n} \sin{\frac{n\pi t}{3}} \\
	\end{aligned}
\end{equation}

% ============================================

\begin{figure}[t]
  \centering
  \subfigure[]{\includegraphics[scale=.35]{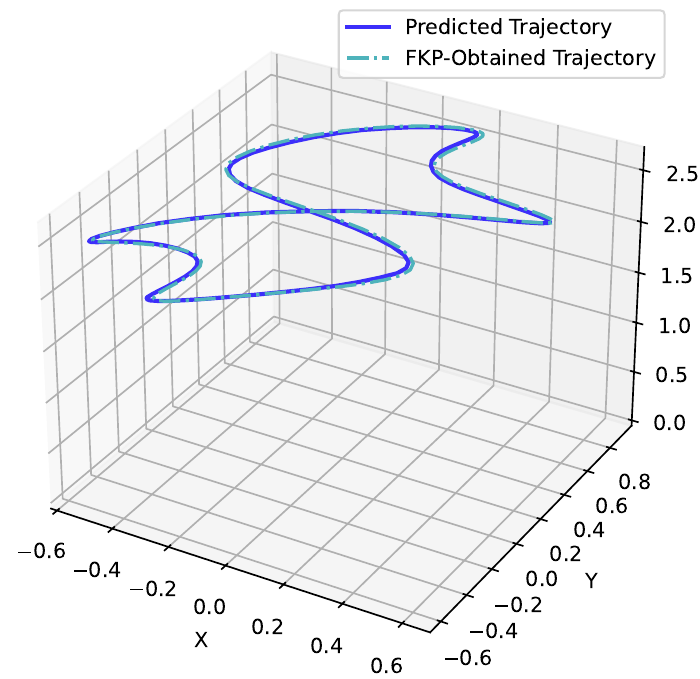} \label{fig:N2-alternative}}
  \hspace{10mm}
  \subfigure[]{\includegraphics[scale=.3]{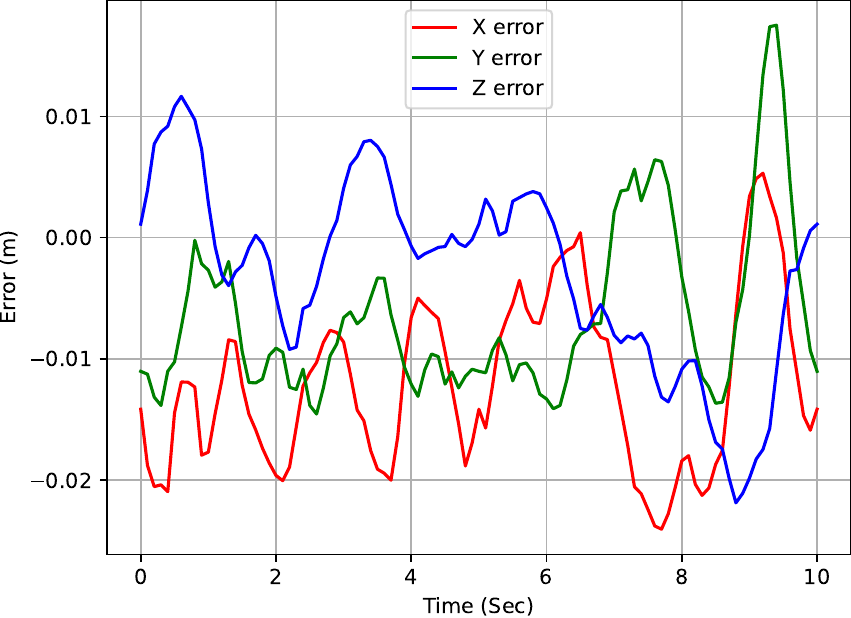} \label{fig:N2-alternative-error}}
  \caption{(a) Desired and predicted trajectory with \textbf{2} Stewart units. (b) Difference between the mathematical model and the neural network.}
  \label{sample-figure-1}
\end{figure}

\begin{figure}[t]
  \centering
  \subfigure[]{\includegraphics[scale=.35]{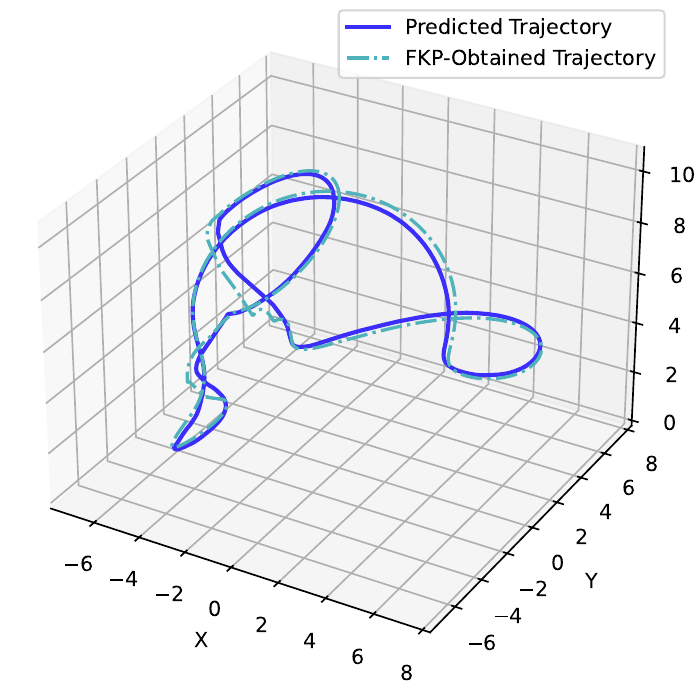} \label{fig:N10-alternative}}
  \hspace{10mm}
  \subfigure[]{\includegraphics[scale=.3]{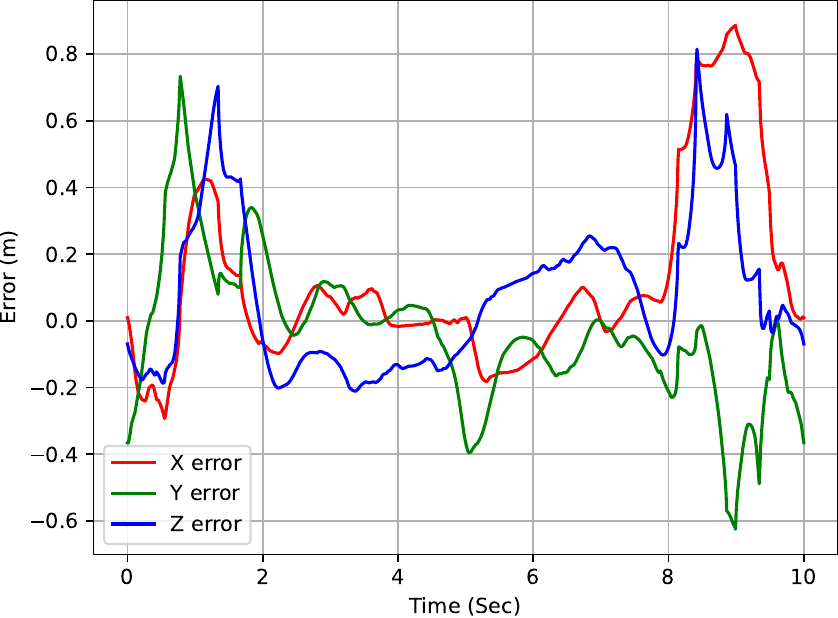} \label{fig:N10-alternative-error}}
  \caption{(a) Desired and predicted trajectory with \textbf{10} Stewart units. (b) Difference between the mathematical model and the neural network.}
  \label{sample-figure-8}
\end{figure}

Figures~\ref{sample-figure-1} and~\ref{sample-figure-8} employ linear combinations of the aforementioned link lengths for the serial-parallel robot with $N = 2$ and $N = 10$ Stewart platforms, respectively. The reason for using these lengths for the actuators is that Fourier functions, due to their mathematical nature, can represent all possible frequencies in a periodic signal and decompose it into its harmonic components. Therefore, using them in model testing allows for evaluating the model's performance across the full range of periodic frequencies. This characteristic makes Fourier-based testing a comprehensive and precise assessment of the model's accuracy and stability over the entire frequency spectrum. Figure~\ref{fig:N10-lengths} illustrates these sinusoidal link lengths.

\begin{figure}[t]
  \centering
  \subfigure[]{\includegraphics[scale=.35]{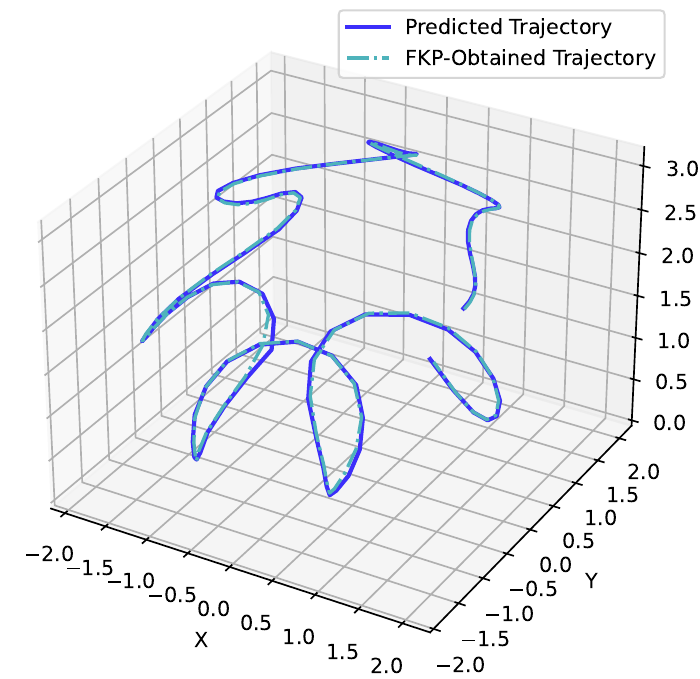} \label{fig:N3-elliptical}}
  \hspace{10mm}
  \subfigure[]{\includegraphics[scale=.3]{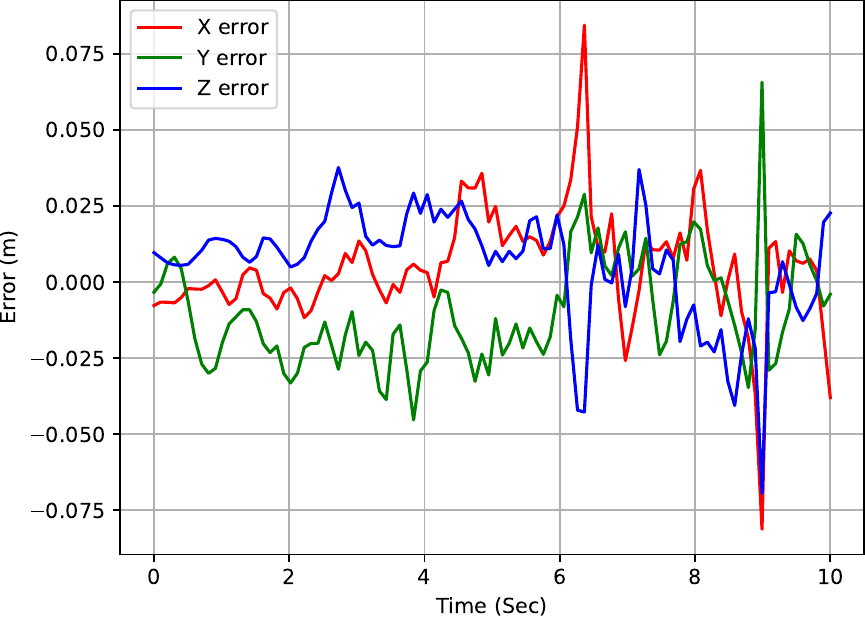} \label{fig:N3-elliptical-error}}
  \caption{(a) Desired and predicted trajectory with \textbf{3} Stewart units. (b) Difference between the mathematical model and the neural network.}
  \label{sample-figure-3}
\end{figure}

\begin{figure}[t]
  \centering
  \subfigure[]{\includegraphics[scale=.35]{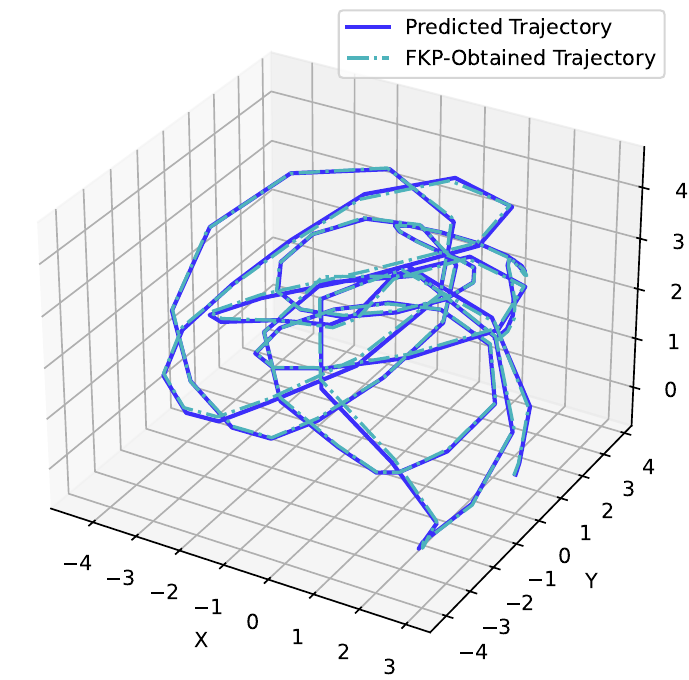} \label{fig:N5-infinity}}
  \hspace{10mm}
  \subfigure[]{\includegraphics[scale=.3]{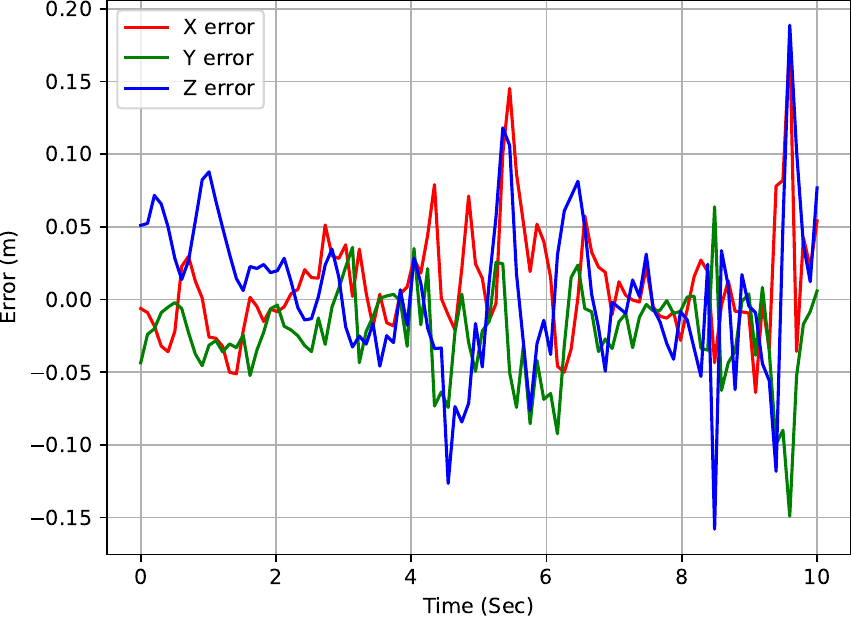} \label{fig:N5-infinity-error}}
  \caption{(a) Desired and predicted trajectory with \textbf{5} Stewart units. (b) Difference between the mathematical model and the neural network.}
  \label{sample-figure-4}
\end{figure}

\begin{figure}[t]
  \centering
  \subfigure[]{\includegraphics[scale=.35]{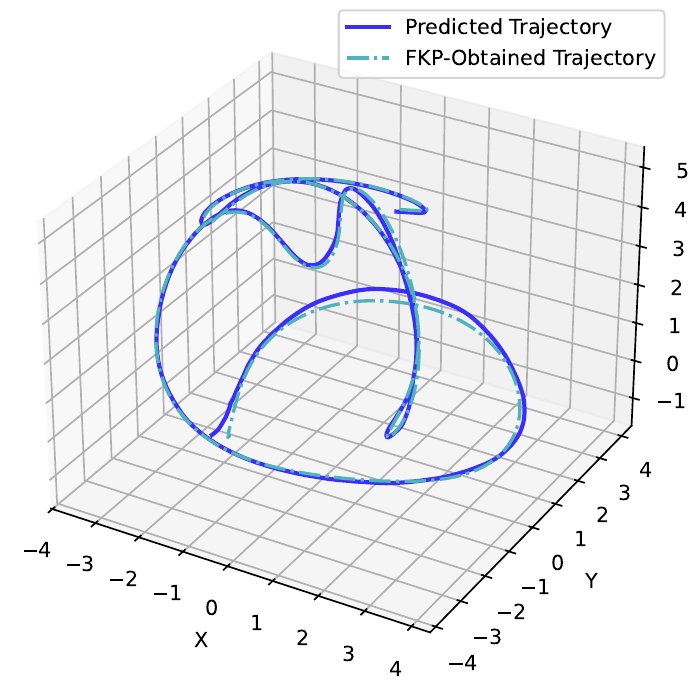} \label{fig:N5-spiral}}
  \hspace{10mm}
  \subfigure[]{\includegraphics[scale=.3]{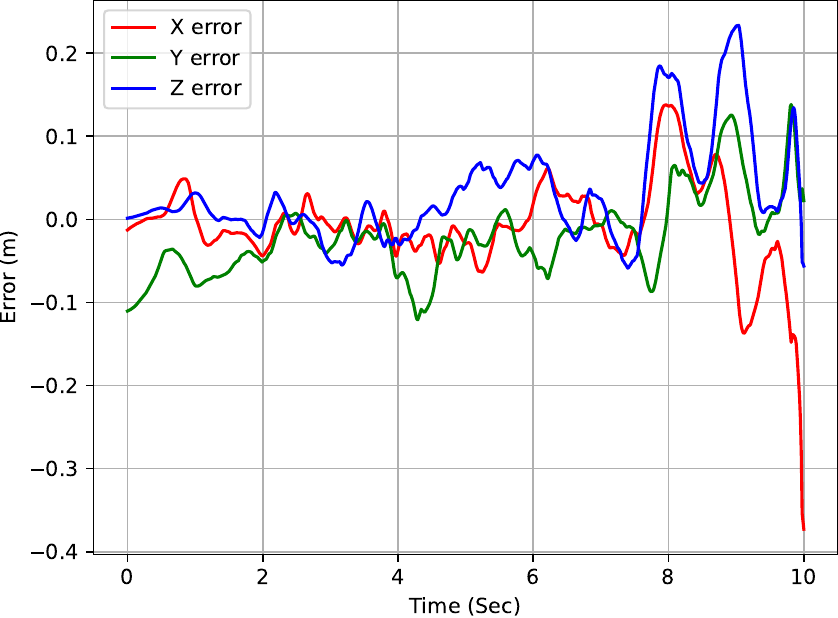} \label{fig:N5-spiral-error}}
  \caption{(a) Desired and predicted trajectory with \textbf{5} Stewart units. (b) Difference between the mathematical model and the neural network.}
  \label{sample-figure-5}
\end{figure}

\begin{figure}[t]
  \centering
  \subfigure[]{\includegraphics[scale=.35]{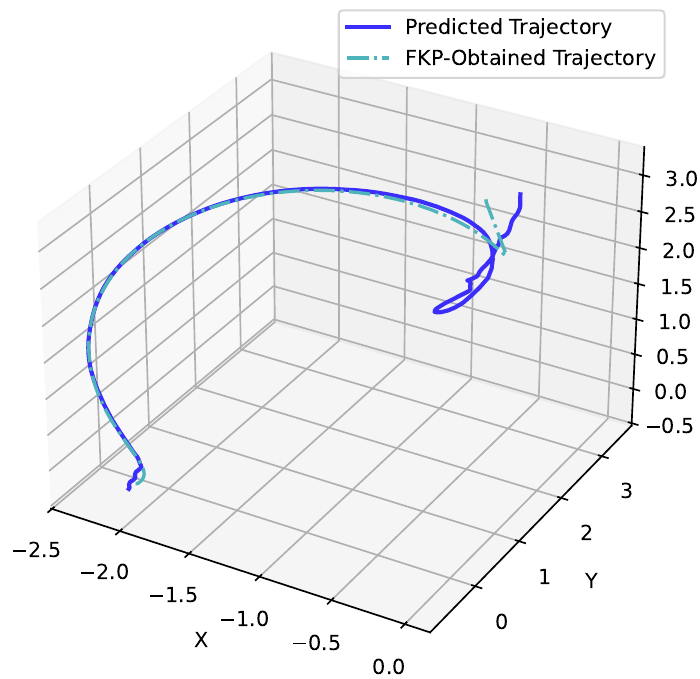} \label{fig:N8-parabolic}}
  \hspace{10mm}
  \subfigure[]{\includegraphics[scale=.3]{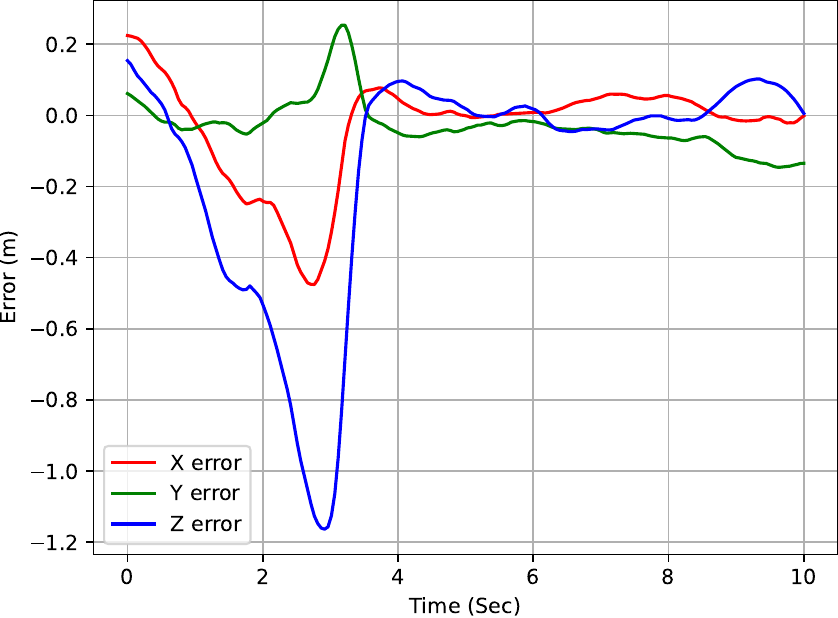} \label{fig:N8-parabolic-error}}
  \caption{(a) Desired and predicted trajectory with \textbf{8} Stewart units. (b) Difference between the mathematical model and the neural network.}
  \label{sample-figure-7}
\end{figure}

\begin{figure}[t]
  \centering
  \subfigure[]{\includegraphics[scale=.35]{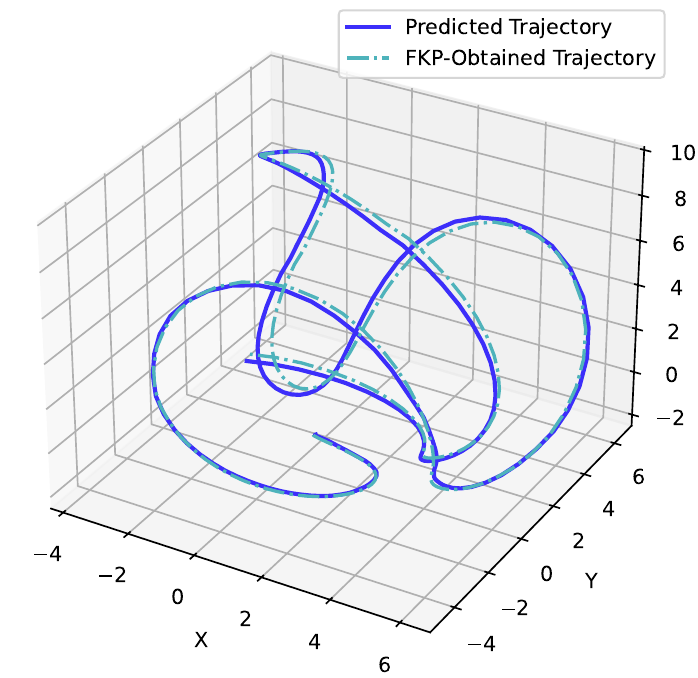} \label{fig:N10-trapezoidal}}
  \hspace{10mm}
  \subfigure[]{\includegraphics[scale=.3]{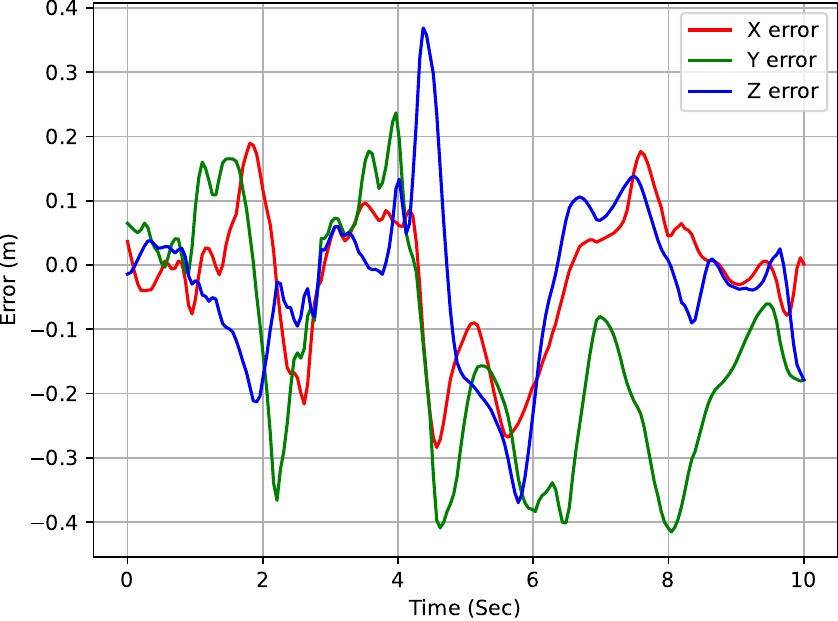} \label{fig:N10-trapezoidal-error}}
  \caption{(a) Desired and predicted trajectory with \textbf{10} Stewart units. (b) Difference between the mathematical model and the neural network.}
  \label{sample-figure-10}
\end{figure}

The other figures, from~\ref{sample-figure-1} to~\ref{sample-figure-10}, represent additional case studies, with the computation times for each model in every case represented in Table~\ref{tab:comparison}.

\section{Conclusion}
In summary, the proposed neural network model for solving the direct kinematics of serial-parallel robots based on Stewart platforms demonstrates performance fully comparable with the numerical models reported in the literature. While its accuracy differs only slightly from the numerical method, this difference is negligible. In terms of computational time, the neural network model is on average approximately \textbf{20} times faster. Moreover, as the number of platforms in the mechanism increases, this temporal advantage becomes even more pronounced, highlighting the high efficiency of the proposed model in practical applications.

Ongoing work could focus on taking acceleration and forces into account to derive the dynamic model of the robot using neural networks in order to realize its application as bio-mimetic actuators or within biomedical engineering domain. Another algorithm is being studied for solving the Inverse Kinematics of serial-parallel mechanisms based on Stewart platforms to solve the hyper-redundancy of such mechanisms at the same time.

% ============================================

\begin{table}[t]
	\caption{Comparison of performance between neural network agent and numerical model.}
	\label{tab:comparison}
	\centering
	% \onehalfspacing
	\begin{tabularx}{0.5\textwidth}{|c|X|X|X|X|X|}
		\hline
		Figure & Number of GS Segments $(N)$ & Neural Network Computation Time (s) & Numerical Model Computation Time (s) & Mximum Euclidean Error (\%) & Average Euclidean Error (\%)\\
		\hline
		\ref{sample-figure-1}	& 	2	& $ 0.2932 $ & $ 4.0351 $ & 1.0 & 0.60 \\
		\hline
		%~\ref{sample-figure-2}	& 	2	& $ 1.5673 $ & $ 22.949 $ & 3.70 & 0.57\\
		% \hline
		\ref{sample-figure-3}	& 	3	& $ 0.3998 $ & $ 5.1162 $ & 2.5 & 0.50 \\
		\hline
		~\ref{sample-figure-4}	& 	5	& $ 0.7063 $ & $ 9.9152 $ & 5.0 & 1.00 \\
		\hline
		\ref{sample-figure-5}	& 	5	& $ 3.7427 $ & $ 59.178 $ & 7.8 & 1.10\\
		\hline
		%~\ref{sample-figure-6}	& 	5	& $ 1.7432 $ & $ 20.187 $ & 3.33 & 1.25\\
		% \hline
		\ref{sample-figure-7}	& 	8	& $ 1.3328 $ & $ 24.700 $ & 4.8 & 1.90\\
		\hline
		\ref{sample-figure-8}	& 	10	& $ 8.4317 $ & $ 168.73 $ & 13.3 & 3.30\\
		\hline
		%~\ref{sample-figure-9}	& 	10	& $ 6.1222 $ & $ 161.24 $ & 8.90 & 3.33 \\
		% \hline
		\ref{sample-figure-10}	& 	10	& $ 1.7369 $ & $ 28.050 $ & 4.4 & 2.22\\
		\hline
		\textbf{Avg}	&  -			 & $ \mathbf{2.6076}	$ &  $\mathbf{50.4101} $ & \textbf{6.97} & \textbf{2.34} \\
		\hline
	\end{tabularx}
\end{table}

% ============================================

% \begin{figure}[t]
%   \centering
%   \subfigure[]{\includegraphics[scale=.35]{fig/NSegments_V2/N2_spiral.pdf} \label{fig:N2-spiral}}
%   \hspace{10mm}
%   \subfigure[]{\includegraphics[scale=.3]{fig/NSegments_V2/N2_spiral_error.pdf} \label{fig:N2-spiral-error}}
%   \caption{(a) Desired and predicted trajectory with \textbf{2} Stewart units. (b) Difference between the mathematical model and the neural network.}
%   \label{sample-figure-2}
% \end{figure}

% ============================================

% ============================================

% ============================================

% \begin{figure}[t]
%   \centering
%   \subfigure[]{\includegraphics[scale=.35]{fig/NSegments_V2/N5_Spiral_New.pdf} \label{fig:N5-new-spiral}}
%   \hspace{10mm}
%   \subfigure[]{\includegraphics[scale=.3]{fig/NSegments_V2/N5_Spiral_New_error.pdf} \label{fig:N5-new-spiral-error}}
%   \caption{(a) Desired and predicted trajectory with \textbf{5} Stewart units. (b) Difference between the mathematical model and the neural network.}
%   \label{sample-figure-6}
% \end{figure}

% ============================================

% ============================================

% ============================================

% \begin{figure}[t]
%   \centering
%   \subfigure[]{\includegraphics[scale=.35]{fig/NSegments_V2/N10_Spiral.pdf} \label{fig:N10-spiral}}
%   \hspace{10mm}
%   \subfigure[]{\includegraphics[scale=.3]{fig/NSegments_V2/N10_Spiral_error.pdf} \label{fig:N10-spiral-error}}
%   \caption{(a) Desired and predicted trajectory with \textbf{10} Stewart units. (b) Difference between the mathematical model and the neural network.}
%   \label{sample-figure-9}
% \end{figure}

% ============================================

\end{document}